\pdfoutput=1
\documentclass{technical_report}
\titleformat*{\paragraph}{\normalsize\sffamily\bfseries}

\usepackage[utf8]{inputenc}
\usepackage[T1]{fontenc}
\usepackage{hyperref}
\usepackage{url}
\usepackage{booktabs}
\usepackage{amsfonts}
\usepackage{amsmath}
\usepackage{amssymb}
\usepackage{amsthm}
\usepackage{mathtools}
\usepackage{etoolbox}
\usepackage{nicefrac}
\usepackage{microtype}
\usepackage{xcolor}
\usepackage{graphicx}
\usepackage{algorithm}
\usepackage{algpseudocode}
\usepackage{multirow}
\usepackage{subcaption}
\usepackage{enumitem}
\usepackage{colortbl}
\usepackage{makecell}
\usepackage[most]{tcolorbox}
\usepackage{textcomp}
\usepackage{upquote}
\usepackage{listings}
\usepackage{pifont}
\usepackage{placeins}
\usepackage{wrapfig}
\usepackage{comment}
\usepackage[toc,page,header]{appendix}
\makeatletter
\renewcommand\part{%
  \if@noskipsec \leavevmode \fi \@afterindentfalse \secdef\@part\@spart}
\renewcommand\@part[2][]{%
  \ifnum \c@secnumdepth >\m@ne
    \refstepcounter{part}%
    \addcontentsline{toc}{part}{\thepart\hspace{1em}#1}%
  \else
    \addcontentsline{toc}{part}{#1}%
  \fi {\parindent \z@ \raggedright \interlinepenalty \@M \normalfont
   \Large \sffamily \bfseries \centering #2\markboth{}{}\par}%
  \nobreak \vskip 1ex \@afterheading} \makeatother
\usepackage{minitoc}
\usepackage{tikz}
\usetikzlibrary{fit,calc}

\lstdefinestyle{promptlisting}{ basicstyle=\footnotesize\ttfamily, breaklines=true,
breakatwhitespace=true, columns=fullflexible, keepspaces=true, upquote=true, }

\definecolor{themecolor}{HTML}{8C1D40}
\definecolor{themetext}{HTML}{191919}
\definecolor{themebg}{HTML}{FAF8F5}   
\definecolor{deepgreen}{HTML}{007F00}
\definecolor{degradred}{HTML}{C00000}
\hypersetup{ colorlinks=true, linkcolor=blue, citecolor=themecolor, filecolor=themecolor,
urlcolor=themecolor, linktocpage}
\hypersetup{pdftitle={AdaOPD: Multi-Turn Adaptive On-Policy Distillation of Large Language Models with Prefix Replay},
pdfkeywords={On-Policy Distillation, Knowledge Distillation, Language Model Agents, Importance Weighting}}

\newcommand{\method}{AdaOPD}
\newcommand{\methodbrand}{\textbf{\textcolor{themecolor}{AdaOPD}}}
\newcommand{\ours}{\method}

\colorlet{oursbg}{red!10}

\theoremstyle{definition} 

\theoremstyle{remark}  \theoremstyle{plain}

\newtcolorbox{findingbox}{%
  colback=themebg, colframe=themecolor, arc=2mm, boxrule=0.8pt,
  left=6pt,right=6pt,top=4pt,bottom=4pt%
}
\newtcolorbox{promptbox}[1][]{%
  colback=themebg, colframe=themecolor, arc=1mm, boxrule=0.5pt,
  left=6pt,right=6pt,top=4pt,bottom=4pt, breakable,
  title={#1}%
}
\tcbset{
  rollouttrajectory/.style={%
    colback=themebg, colframe=themecolor, arc=0mm, boxrule=0.3pt,
    left=6pt,right=6pt,top=4pt,bottom=4pt, enhanced, breakable,
    fontupper=\footnotesize\ttfamily%
  } }
\newtcolorbox{promptcard}[1]{%
  enhanced jigsaw, breakable, colback=white, colframe=themecolor, arc=1.5mm, boxrule=0.7pt,
  left=6pt, right=6pt, top=4pt, bottom=4pt, title={\sffamily\bfseries #1},
  colbacktitle=themecolor, coltitle=white, fonttitle=\small}
\newtcolorbox{titledcard}[2][]{%
  enhanced, breakable, colback=white, colframe=themecolor, arc=1.5mm, boxrule=0.7pt,
  left=6pt, right=6pt, top=5pt, bottom=5pt, title={\sffamily\bfseries #2},
  colbacktitle=themecolor, coltitle=white, fonttitle=\small, #1}

\colorlet{mypink}{red!30} \colorlet{myblue}{orange!30} \colorlet{mypurple}{green!10}

\renewcommand \thepart{}

\makeatletter\renewcommand*{\@dotsep}{10000}\makeatother \doparttoc \faketableofcontents

\title{\textcolor{themecolor}{AdaOPD}: Multi-Turn Adaptive On-Policy Distillation of LLM Agents with Prefix Replay}

\affiliation[1]{Arizona State University}
\affiliation[2]{University of Southern California}

\author[1]{Xiaolin Zhou}
\author[1]{Jinbo Liu}
\author[2]{Zheng Luo}
\author[1]{Xiyang Hu}

\correspondence{\email{xzhou226@asu.edu}, \email{xiyanghu@asu.edu}}

\metadata[Code]{The code will be made publicly available.}

\logo[1.6cm]{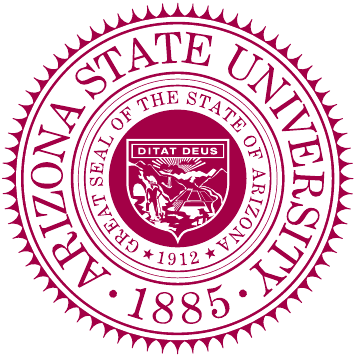}

\begin{document}

\maketitle   

\begin{abstract}
\vspace{-0.5em}
On-policy distillation (OPD) trains a student on its own samples with dense supervision from a teacher, but for multi-turn agents every update must interact with the environment. Prefix replay avoids this cost. It replays histories recorded by the teacher, lets the student generate output for the current turn only, and queries the teacher at each token position. Each replayed state, however, joins two segments from different sources: the replayed history may be one the student would rarely reach, and the teacher may assign low probability to the tokens the student has already generated in that turn. We propose AdaOPD, an adaptive on-policy distillation method for multi-turn agents trained with prefix replay. Its adaptivity has two components: adaptive history sampling decides which replayed histories the student trains on, and adaptive token weighting scales supervision at each position in the student's output for the current turn. Both components follow from a KL projection over states that pair a replayed history with the tokens already generated in the current turn, whose solution factorizes into a history weight, a tempered student-to-teacher likelihood ratio on recorded teacher outputs, and a token-prefix weight, a tempered teacher-to-student ratio on the student's preceding tokens. The history weight decides which records are replayed and the token-prefix weight scales per-token KL supervision. We evaluate AdaOPD on mathematical reasoning with a Python interpreter, distilling Qwen3-30B-A3B-Instruct into Qwen3-8B. AdaOPD achieves a state-of-the-art macro-average accuracy across six benchmarks.  Including the amortized cost of replay-pool scoring, AdaOPD reduces rollout time per update by an estimated 75\% compared with fully online OPD.
\vspace{0.4cm}   
\end{abstract}

\section{Introduction}
\label{sec:intro}

Knowledge distillation trains a smaller student to imitate a stronger teacher~\citep{hinton2015distilling,kim2016sequence}. When training uses only teacher-generated sequences, the student receives no supervision on prefixes arising from its own mistakes, which can compound at inference time~\citep{ross2011reduction,bengio2015scheduled}. On-policy distillation (OPD) samples sequences from the student and queries the teacher at each token position~\citep{gu2024minillm,agarwal2024gkd,thinkingmachines2025onpolicy}. This provides dense feedback on the prefixes the student encounters during generation.

Language-model agents solve tasks over multiple turns, interleaving generated outputs with observations from code execution, retrieval, and other tool calls~\citep{yao2022react,schick2023toolformer,feng2025retool,jin2025search}. Online OPD must run the student's tool calls in a live environment to obtain the observations that condition later turns. ReOPD replaces these interactions with prefix replay~\citep{liao2026reopd}. It samples a history from a fixed pool of teacher trajectories, generates the student's output for the current turn, and queries the teacher at each token position. The pool can reuse trajectories collected during the teacher's reinforcement learning (RL). On tool-integrated mathematics and search, \citet{liao2026reopd} report accuracy comparable to or higher than online OPD and at least a fourfold reduction in rollout time per update.

Each prediction context in prefix replay combines a recorded teacher history with the tokens already generated by the student in the current turn. This creates two distribution mismatches. First, a replayed history may be unlikely under the student and therefore poorly represent the situations it encounters at deployment. ReOPD favors earlier turns because student-to-teacher history likelihood ratios tend to decline with depth~\citep{liao2026reopd}. Its fixed schedule assigns equal priority to histories at the same turn and applies uniform supervision within each turn. Second, the teacher may assign low probability to the tokens already generated by the student, which can make its feedback at the next position less reliable~\citep{xie2026positionbias}. Token-level OPD methods address supervision within student outputs through disagreement-based reweighting or token selection~\citep{xie2026positionbias,xu2026tip}. These methods operate on token positions within a given rollout, leaving open which histories to sample from a fixed replay pool without live environment interaction.

AdaOPD addresses both mismatches with a KL projection that balances three reference distributions: complete student execution, complete teacher execution, and prefix replay (Section~\ref{sec:distribution}). The resulting density ratio has two factors. The \emph{history weight} compares student and teacher likelihoods of the recorded teacher outputs and increases the replay probability of histories more compatible with student execution. The \emph{token weight} compares teacher and student likelihoods of the tokens already generated in the current turn and increases supervision at positions where the preceding tokens are more compatible with the teacher.

AdaOPD achieves state-of-the-art accuracy on mathematical reasoning with Python and reduces rollout time per update by an estimated 75\% compared with fully online OPD, including the amortized cost of replay-pool scoring (Section~\ref{sec:experiments}). After 100 updates, AdaOPD achieves 58.7\% macro-average accuracy across six benchmarks, compared with 57.4\% for ReOPD at the same checkpoint and 56.5\% for the published online OPD baseline. For robustness check, we also evaluate both replay methods at 60, 100, 140, and 200 updates; AdaOPD scores 1.3 to 1.8 percentage points higher than ReOPD at every matched checkpoint.

\paragraph{Contributions.}
\begin{itemize}
  \setlength{\itemsep}{1pt}
  \setlength{\topsep}{2pt}
  \item We study how to allocate teacher supervision when a multi-turn student trains from a fixed replay pool. Which recorded histories are representative of the states the student will encounter, and how much weight should teacher feedback receive given the tokens the student has already generated in the current turn? We formulate these two decisions as a single KL projection and derive a likelihood ratio for each.
  \item We implement the history factor through replay sampling and the token factor through a detached multiplier on the per-token reverse-KL loss. Both factors are tempered. The history sampler can be refreshed periodically, and the token weights reuse log probabilities computed during generation and distillation.
  \item We benchmark AdaOPD against ReOPD using the same training pipeline and replay pool, with evaluations at matched training lengths. We also quantify how the two weights redistribute replay and token-level supervision and measure the cost of scoring the pool.
\end{itemize}

\section{Related Work}
\label{sec:related}

\paragraph{On-policy distillation.}
Knowledge distillation trains a student on a teacher's outputs~\citep{hinton2015distilling}, and sequence-level distillation trains autoregressive students on teacher-generated sequences~\citep{kim2016sequence}. OPD addresses the resulting train--inference mismatch by evaluating the teacher on student-generated sequences. MiniLLM optimizes reverse KL with policy gradients~\citep{gu2024minillm}, GKD mixes student and teacher samples under a generalized divergence~\citep{agarwal2024gkd}, and DistiLLM studies alternative divergences and ways to use student samples~\citep{ko2024distillm,ko2025distillm2}. Speculative knowledge distillation lets the teacher replace poorly ranked student tokens~\citep{xu2024speculativekd}. A per-token KL to the teacher also provides dense supervision in recent reasoning-model training~\citep{thinkingmachines2025onpolicy,yang2025qwen3}. Prefix replay adds a recorded interaction history to the student-generated context, introducing a distribution mismatch at the history level.

\paragraph{Distillation for multi-turn agents.}
Language-model agents interleave reasoning with code execution, retrieval, and search~\citep{yao2022react,schick2023toolformer,nakano2021webgpt}. ToRA trains tool-integrated mathematical reasoning agents with imitation learning~\citep{gou2023tora}, and RL with verifiable rewards has further improved tool-integrated mathematics and search~\citep{feng2025retool,jin2025search}. Fine-tuning smaller agents on stronger agents' trajectories is a common alternative~\citep{chen2023fireact,chen2024agentflan}, although it exposes the student only to recorded histories during training. Online OPD visits histories under the student policy and requires executing its actions. ReOPD~\citep{liao2026reopd} instead replays teacher histories and favors earlier turns through geometric decay. We retain replay and use policy likelihoods to adjust both history sampling and supervision within the current action.

\paragraph{Distribution correction and replay prioritization.}
Density ratios provide a classical correction for covariate shift~\citep{shimodaira2000improving,sugiyama2007covariate}. Imitation learning can address the shift between expert and learner states by collecting learner states interactively~\citep{ross2011reduction}, while scheduled sampling and sequence-level training address related mismatches in generation~\citep{bengio2015scheduled,ranzato2016sequence,lamb2016professor}. In off-policy RL, products of per-step likelihood ratios can have high variance over long horizons~\citep{precup2000eligibility}. Retrace and V-trace use truncation or clipping to improve stability~\citep{munos2016safe,espeholt2018impala}. Prioritized replay changes how often transitions are sampled~\citep{schaul2016prioritized}, and offline RL studies learning from fixed data~\citep{levine2020offline}. Our history ratio defines replay priorities for a supervision distribution informed by both policies.

\paragraph{Token-level weighting and selection.}
Token selection has been used in pretraining~\citep{lin2024rho} and in RL for reasoning~\citep{wang2025beyond}. For OPD, \citet{xie2026positionbias} report weaker supervision later in long student rollouts and propose IW-OPD, which downweights positions using accumulated absolute student--teacher discrepancies. TIP~\citep{xu2026tip} selects positions based on student entropy and teacher--student divergence. We instead use a signed, cumulative ratio over earlier tokens. As a result, later tokens that are more likely under the teacher can increase subsequent weights.

\section{Method}
\label{sec:method}

AdaOPD distills a student from a fixed pool of multi-turn teacher trajectories by source-aware prefix reweighting. The method separates two allocation decisions and makes each adaptive. \emph{Adaptive history sampling} decides which histories to replay, using a history-level weight as the replay sampler. \emph{Adaptive token weighting} decides how strongly to supervise each token position after replay, using a token-prefix weight in the distillation loss. Both weights compare the student with the fixed teacher: the history weight uses a student snapshot refreshed every $K$ updates, and the token-prefix weight uses the current student that generates the action.

\begin{figure}[tb]
  \centering
  \includegraphics[width=\textwidth]{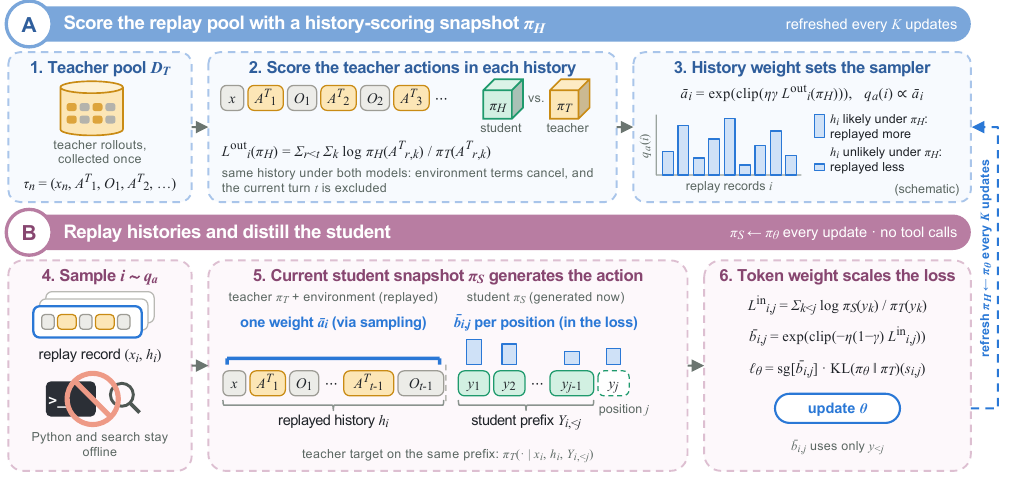}
  \caption{\textbf{Overview of AdaOPD.} \textbf{(A) History sampling.} Every $K$ updates, the student snapshot $\pi_H$ scores the recorded teacher outputs in the replay pool (1--2, gold). Environment observations (gray) condition both policies and cancel from the likelihood ratio. The clipped history weights $\bar a_i$ define the replay sampler $q_a$, which is cached until the next refresh (3). The bar chart is schematic. \textbf{(B) Token weighting.} At each update, we draw a history from $q_a$ (4) and generate the student's output for the current turn with the latest student snapshot $\pi_S$ (5, green). At position $j$, the teacher-to-student likelihood ratio on the preceding tokens $y_{<j}$ gives a clipped weight $\bar b_{i,j}$ for the reverse-KL loss (6).}
  \label{fig:overview}
\end{figure}

\subsection{Setup and Notation}
\label{sec:setup}

\paragraph{Policies and interaction histories.}
Let $\pi_T$ be the fixed teacher $T$ and $\pi_\theta$ the trainable student $S$. At the start of each optimizer update, we snapshot the student as $\pi_S\gets\pi_\theta$ to generate actions and supply their token log probabilities. Every $K$ updates, we also snapshot the student as $\pi_H\gets\pi_\theta$ to rescore the pool and rebuild the history sampler $q_a$. We cache $\pi_H$ and $q_a$ until the next refresh. The population quantities in Section~\ref{sec:distribution}, such as $P_S$ and $p_S$, refer to the current student $\pi_S$. The policies share a tokenizer and vocabulary $\mathcal V$. All likelihoods refer to the actual sampling policies. In our experiments, sampling uses temperature one without top-$k$ or top-$p$ truncation.

The fixed teacher pool contains $M$ trajectories,
\begin{equation}
\mathcal D_T=\{\tau_n\}_{n=1}^{M},
\qquad
\tau_n=\bigl(x_n,(A_{n,r}^{T},O_{n,r})_{r=1}^{R_n}\bigr).
\label{eq:pool}
\end{equation}
The task input $x_n$ includes the initial observation. We use \emph{action} to denote the entire sequence of tokens generated by the policy in one interaction turn, including a sampled termination token when applicable. At turn $r$, the teacher generates action $A_{n,r}^{T}=(A_{n,r,1}^{T},\ldots,A_{n,r,m_{n,r}}^{T})$, and the environment returns $O_{n,r}$.

The history available before turn $t$ is
\begin{equation}
H_{n,t}^{T}
=
\bigl(A_{n,1}^{T},O_{n,1},\ldots,
A_{n,t-1}^{T},O_{n,t-1}\bigr),
\label{eq:history}
\end{equation}
with $H_{n,1}^{T}=\varnothing$. Within a recorded action, the context preceding its $k$-th token is $s_{n,r,k}^{T}=(x_n,H_{n,r}^{T},A_{n,r,<k}^{T})$.

\paragraph{Replay records and student actions.}
Following prefix replay~\citep{liao2026reopd}, we expand the trajectories into $N=\sum_{n=1}^{M}R_n$ replay records. Each index $i$ identifies a pair $(n,t_i)$, with task $x_i=x_n$ and history $h_i=H_{n,t_i}^{T}$. Given a sampled record, the action-sampling snapshot generates a new current-turn action
\begin{equation}
Y_i=(y_{i,1},\ldots,y_{i,J_i})
\sim\pi_S(\cdot\mid x_i,h_i),
\qquad J_i\leq J_{\max},
\label{eq:student-action}
\end{equation}
where $J_{\max}$ is a fixed generation limit. Its $j$-th prediction context is $s_{i,j}=(x_i,h_i,Y_{i,<j})$. The teacher predicts at each position given the same context. Each rollout stops after the current action, with no tool call or subsequent observation.

The density-ratio derivation assumes an unfiltered pool collected by $\pi_T$, shared environment dynamics, and common policy support on scored events. If the collection policy differs from $\pi_T$, its behavior probabilities are needed for an exact correction; scoring against $\pi_T$ alone then defines compatibility weights rather than an exact collection-distribution correction.

\subsection{A Source-Aware Supervision Distribution}
\label{sec:distribution}

\paragraph{Distributions over histories and current-action tokens.}
We extend the history-distribution formulation of
prefix replay~\citep{liao2026reopd} to states that pair histories with the tokens generated so far in the current action. Fix a task $x$, an interaction turn $t$, and a token position $j$. Let $d_\pi^t(h\mid x)$ denote the probability of reaching history $h$ when policy $\pi$ interacts with the environment, and let
\begin{equation}
p_\pi^{<j}(u\mid x,h)
=
\prod_{k=1}^{j-1}\pi(u_k\mid x,h,u_{<k})
\label{eq:prefix-probability}
\end{equation}
be the probability of generating the first $j-1$ tokens $u$ of the current action. For this population argument, terminated interactions and completed actions are extended with absorbing symbols; padded states carry zero loss. This defines state distributions at every fixed $(t,j)$ without conditioning on survival.

Suppressing $(x,t,j)$ for readability, define three distributions over states $(h,u)$:
\begin{equation}
\begin{aligned}
P_S(h,u) &= d_S^t(h\mid x)\,p_S^{<j}(u\mid x,h),\\
P_T(h,u) &= d_T^t(h\mid x)\,p_T^{<j}(u\mid x,h),\\
Q(h,u)   &= d_T^t(h\mid x)\,p_S^{<j}(u\mid x,h).
\end{aligned}
\label{eq:state-distributions}
\end{equation}
The subscripts $S$ and $T$ refer to $\pi_S$ and $\pi_T$. The distributions $P_S$ and $P_T$ describe full executions by the student and teacher. The replay distribution $Q$ combines the teacher's history marginal with the student's conditional distribution of preceding action tokens. Its history marginal can therefore differ from that of $P_S$, while its conditional distribution of preceding action tokens can differ from that of $P_T$.

\paragraph{Projection over prediction contexts.}
Let $\rho$ denote the distribution of prediction contexts at which we allocate supervision. For $\gamma,\eta\in[0,1]$, we choose $\rho$ by solving
\begin{equation}
\begin{aligned}
\rho^\star=\arg\min_\rho\;\bigl\{&
\eta\gamma D_{\mathrm{KL}}(\rho\Vert P_S)
+\eta(1-\gamma)D_{\mathrm{KL}}(\rho\Vert P_T)
+(1-\eta)D_{\mathrm{KL}}(\rho\Vert Q)\bigr\}.
\end{aligned}
\label{eq:auxiliary-projection}
\end{equation}
The parameter $\eta$ controls the overall departure from replay, and $\gamma$ controls the balance between student-state relevance and teacher compatibility. Teacher likelihood serves as a proxy for compatibility with the teacher's generation distribution.

Expanding the KL terms gives
\begin{equation}
\rho^\star(h,u)
=
\frac{
P_S(h,u)^{\eta\gamma}
P_T(h,u)^{\eta(1-\gamma)}
Q(h,u)^{1-\eta}
}{Z_{x,t,j}},
\label{eq:projection-solution}
\end{equation}
where $Z_{x,t,j}$ is the normalizing constant over $(h,u)$.
Dividing by $Q$ yields
\begin{equation}
\frac{\rho^\star(h,u)}{Q(h,u)}
=
\frac{a(h)b(h,u)}{Z_{x,t,j}},
\label{eq:weight-factorization}
\end{equation}
with
\begin{equation}
\begin{aligned}
a(h)
&=\left(\frac{d_S^t(h\mid x)}{d_T^t(h\mid x)}\right)^{\eta\gamma},\\
b(h,u)
&=\left(\frac{p_T^{<j}(u\mid x,h)}
{p_S^{<j}(u\mid x,h)}\right)^{\eta(1-\gamma)}.
\end{aligned}
\label{eq:ideal-weights}
\end{equation}
The ratio directions differ because the history and current-action tokens have different sources: $a$ reweights teacher histories toward student occupancy, whereas $b$ reweights preceding student tokens toward teacher compatibility. With $\eta=\gamma=1$, only the history correction remains, since $Q$ already uses tokens generated so far in the current student action. With $\eta=0$, both weights equal one. We write
\begin{equation}
\alpha_h=\eta\gamma,
\qquad
\alpha_t=\eta(1-\gamma)
\label{eq:segment-temperatures}
\end{equation}
for the exponents of the history and token weights. They are the effective strengths of the two weights: $\eta=\alpha_h+\alpha_t$ sets their total, and, for $\eta>0$, $\gamma=\alpha_h/(\alpha_h+\alpha_t)$ splits it between the two segments.

The projection supplies relative weights for each fixed $(x,t,j)$. In training, we use these factors without estimating the per-position normalizers $Z_{x,t,j}$. Section~\ref{sec:optimization} defines the resulting finite-pool objective.

\subsection{Computing the Two Weights}
\label{sec:weights}

\paragraph{History-level likelihood ratios.}
For replay record $i=(n,t_i)$ and a student policy $\pi$, define
\begin{equation}
L_i^{\mathrm{out}}(\pi)
=\sum_{r=1}^{t_i-1}\sum_{k=1}^{m_{n,r}}
\log\frac{
\pi(A_{n,r,k}^{T}\mid s_{n,r,k}^{T})
}{
\pi_T(A_{n,r,k}^{T}\mid s_{n,r,k}^{T})
}.
\label{eq:outer-ratio}
\end{equation}
For the current student,
\[
L_i^{\mathrm{out}}(\pi_S)
=\log\frac{d_S^{t_i}(h_i\mid x_i)}{d_T^{t_i}(h_i\mid x_i)},
\]
because the environment response probabilities cancel under shared dynamics. The observations still condition both policies, and the sum covers only the recorded action tokens before turn $t_i$. The ideal history ratio is defined for the current student $\pi_S$; between pool rescoring events, we use its cached estimate $L_i^{\mathrm{out}}(\pi_H)$ computed under $\pi_H$.

\paragraph{Likelihood ratios over preceding action tokens.}
For a newly generated student action, define
\begin{equation}
L_{i,j}^{\mathrm{in}}
=
\sum_{k=1}^{j-1}
\log\frac{\pi_S(y_{i,k}\mid s_{i,k})}
{\pi_T(y_{i,k}\mid s_{i,k})}.
\label{eq:inner-ratio}
\end{equation}
This quantity compares the policies on the same student-generated prefix and always uses the current snapshot $\pi_S$ that generated it. Importantly, the weight for position $j$ depends only on tokens before $j$. The likelihood ratio of $y_{i,j}$ affects subsequent positions, not its own weight. Hence $L_{i,1}^{\mathrm{in}}=0$, and a new disagreement does not directly suppress the supervision assigned to the position where it first occurs.

\paragraph{Tempering and clipping.}
The unmodified weights are
$a_i=\exp(\alpha_h L_i^{\mathrm{out}}(\pi_H))$ and
$b_{i,j}=\exp(-\alpha_t L_{i,j}^{\mathrm{in}})$, with $\alpha_h$ and $\alpha_t$ from Equation~\eqref{eq:segment-temperatures}.
To control their range, we use
\begin{equation}
\begin{aligned}
\bar a_i
&=\exp\!\left(
\operatorname{clip}(\alpha_h L_i^{\mathrm{out}}(\pi_H),-c_a,c_a)
\right),\\
\bar b_{i,j}
&=\exp\!\left(
\operatorname{clip}(-\alpha_t L_{i,j}^{\mathrm{in}},-c_b,c_b)
\right),
\end{aligned}
\label{eq:clipped-weights}
\end{equation}
where $c_a,c_b>0$ and
$\operatorname{clip}(z,l,u)=\min\{u,\max\{l,z\}\}$.
We retain the unclipped running log-ratio sum and clip only when constructing a weight. Signed increments can therefore raise or lower subsequent weights. The clipped weights bound the influence of extreme ratios in the finite-pool objective.

\subsection{Replay Sampling and Weighted Distillation}
\label{sec:optimization}

\paragraph{Adaptive history sampling.}
We sample replay records with replacement, with probabilities proportional to their clipped history weights:
\begin{equation}
q_a(i)
=
\frac{\bar a_i}{\sum_{m=1}^{N}\bar a_m}
=
\operatorname{softmax}_i(\log\bar a).
\label{eq:history-sampler}
\end{equation}
The normalization runs over the $N$ records in the pool. When the pool has already been subsampled by turn, as in our experiments (Section~\ref{sec:exp-setup}), $q_a$ reweights the retained records. We write $q_a(\cdot;\pi_H)$ to make its dependence on the history-scoring snapshot explicit.

Figure~\ref{fig:overview} summarizes how the history sampler and token weights fit into each training update.

\paragraph{Adaptive token weighting.}
At a sampled context $s$, we minimize the full-vocabulary conditional reverse KL
\begin{equation}
\begin{aligned}
\ell_\theta(s)
&=D_{\mathrm{KL}}\bigl(
\pi_\theta(\cdot\mid s)\Vert\pi_T(\cdot\mid s)
\bigr)\\
&=\sum_{v\in\mathcal V}\pi_\theta(v\mid s)
\log\frac{\pi_\theta(v\mid s)}{\pi_T(v\mid s)}.
\end{aligned}
\label{eq:token-kl}
\end{equation}
As in the on-policy distillation recipe of \citet{thinkingmachines2025onpolicy} and ReOPD's released implementation in Slime~\citep{liao2026reopd,slime_github}, we optimize it with the sampled-token estimator. For the token $y\sim\pi_S(\cdot\mid s)$ that was actually generated, we use the surrogate
\begin{equation}
\hat\ell_\theta(s,y)
=\operatorname{sg}\!\left[\log\frac{\pi_S(y\mid s)}{\pi_T(y\mid s)}\right]
\frac{\pi_\theta(y\mid s)}{\operatorname{sg}[\pi_S(y\mid s)]},
\label{eq:token-surrogate}
\end{equation}
whose gradient at $\pi_\theta=\pi_S$ is an unbiased single-sample estimate of $\nabla_\theta\ell_\theta(s)$, because $\mathbb E_{y\sim\pi_\theta}[\nabla_\theta\log\pi_\theta(y\mid s)]=0$. It needs only the teacher's log probability of the sampled token. For an action $Y$ sampled at record $i$, let
\begin{equation}
\begin{aligned}
F_\theta(i,Y;\pi_S)
&=
\frac{1}{|Y|}
\sum_{j=1}^{|Y|}
\operatorname{sg}[\bar b_{i,j}(Y_{<j})]\,
\hat\ell_\theta(s_{i,j},y_{i,j}),
\end{aligned}
\label{eq:action-loss}
\end{equation}
where $\operatorname{sg}$ denotes stop-gradient, the argument of $\bar b_{i,j}$ makes its dependence on the preceding tokens explicit, and $\pi_S$ indicates that $\bar b_{i,j}$ is computed from the current action-sampling snapshot. The empirical objective is
\begin{equation}
\mathcal L(\theta;\pi_S,\pi_H)
=
\mathbb E_{\substack{i\sim q_a(\cdot;\pi_H)\\
Y\sim\pi_S(\cdot\mid x_i,h_i)}}
\left[F_\theta(i,Y;\pi_S)\right].
\label{eq:training-objective}
\end{equation}
Here $q_a$ and $\bar a_i$ depend on the cached snapshot $\pi_H$, whereas $Y$ and $\bar b_{i,j}$ depend on the current snapshot $\pi_S$.
For a minibatch $\mathcal B$ of $B$ independently sampled record--action pairs, its unbiased estimator is
\begin{equation}
\widehat{\mathcal L}
=
\frac{1}{B}\sum_{(i,Y)\in\mathcal B}F_\theta(i,Y;\pi_S).
\label{eq:minibatch-loss}
\end{equation}
Here $\mathcal B$ is a multiset: repeated history indices are paired with independently sampled actions and counted separately. Each action loss is the mean over its own tokens, exactly as in ReOPD, so the only differences from ReOPD are the history sampler $q_a$ and the detached token multiplier $\bar b_{i,j}$. We do not divide each action loss by $\sum_j\bar b_{i,j}$, which would remove differences in its total supervision weight.

\begin{algorithm}[t]
\caption{\methodbrand{}: adaptive history sampling and adaptive token weighting for prefix replay}
\label{alg:source-aware}
\begin{algorithmic}[1]
\Require Teacher pool $\mathcal D_T$, fixed teacher $\pi_T$, student
parameters $\theta$; number of OPD iterations $U$, batch size $B$,
history-sampler refresh interval $K$; $\eta,\gamma,c_a,c_b$.
\State Expand $\mathcal D_T$ into replay records $\{(x_i,h_i)\}_{i=1}^{N}$.
\State Cache teacher log probabilities on recorded action tokens.
\For{OPD iteration $u=0,\ldots,U-1$}
    \If{$u\bmod K=0$}
        \State Freeze the history-scoring snapshot $\pi_H\gets\pi_\theta$.
        \State Score recorded trajectories with $\pi_H$.
        \State Compute $L_i^{\mathrm{out}}(\pi_H)$ for all records using
        Eq.~\eqref{eq:outer-ratio}.
        \State Compute $\bar a$ and $q_a$ using
        Eqs.~\eqref{eq:clipped-weights} and~\eqref{eq:history-sampler}.
    \EndIf
    \State Freeze the action-sampling snapshot $\pi_S\gets\pi_\theta$.
    \State Draw $B$ indices from the cached $q_a$ with replacement.
    \State $L\gets0$.
    \For{each sampled index $i$}
        \State Generate $Y\sim\pi_S(\cdot\mid x_i,h_i)$;
        retain sampled-token log probabilities.
        \State Score the sampled tokens of $Y$ with $\pi_T$.
        \State $z\gets0$.
        \For{$j=1,\ldots,|Y|$}
            \State $s\gets(x_i,h_i,Y_{<j})$.
            \State $b\gets\exp(\operatorname{clip}(-\alpha_t z,-c_b,c_b))$.
            \State $L\gets L+\operatorname{sg}[b]\,\hat\ell_\theta(s,Y_j)/|Y|$.
            \State $z\gets z+\log\pi_S(Y_j\mid s)-\log\pi_T(Y_j\mid s)$.
        \EndFor
    \EndFor
    \State Update $\theta$ once using $\nabla_\theta[L/B]$.
\EndFor
\State \Return $\pi_\theta$.
\end{algorithmic}
\end{algorithm}

\paragraph{Equivalence to history loss weighting.}
Let $Z_a=N^{-1}\sum_i\bar a_i$, with $\bar a_i$ computed under $\pi_H$. Then
\begin{equation}
\begin{aligned}
\mathcal L(\theta;\pi_S,\pi_H)
&=
\frac{1}{N Z_a}
\sum_{i=1}^{N}\bar a_i\,
\mathbb E_{Y\sim\pi_S(\cdot\mid x_i,h_i)}
[F_\theta(i,Y;\pi_S)].
\end{aligned}
\label{eq:sampling-equivalence}
\end{equation}
For fixed weights, sampling from $q_a$ is therefore equivalent to applying the normalized history weight to the expected action loss under uniform replay. The minibatch loss applies only the token factor because sampling already accounts for the history factor.

\paragraph{Optimization and computation.}
Each OPD iteration refreshes $\pi_S$, draws a minibatch, and takes one optimizer step. At iterations $u$ with $u\bmod K=0$, it also refreshes $\pi_H$ and $q_a$. The current actions are thus on-policy for the pre-update student, while the history-scoring snapshot can lag by up to $K-1$ updates. Gradients flow only through $\pi_\theta$ in the sampled-token surrogate.

We cache the teacher's log probabilities on recorded actions. At each refresh, one teacher-forced pass of $\pi_H$ per trajectory supplies the student log probabilities, and cumulative sums give the ratios for all histories in that trajectory. The token weights reuse student log probabilities from generation and teacher scores from distillation. Algorithm~\ref{alg:source-aware} summarizes the procedure.

\section{Experiments}
\label{sec:experiments}

We evaluate AdaOPD in the same multi-turn agentic setting with ReOPD~\citep{liao2026reopd}. We examine whether AdaOPD improves distillation accuracy over OPD and ReOPD and measure the cost of scoring the replay pool. Both methods use the released models, replay pool, and evaluation data from ReOPD's mathematical reasoning setting with a Python interpreter~\citep{liao2026reopd}. We train both methods through the same pipeline.

\subsection{Experimental Setup}
\label{sec:exp-setup}

\paragraph{Models.}
We distill Qwen3-30B-A3B-Instruct into Qwen3-8B~\citep{yang2025qwen3}, the pair with the largest models among ReOPD's settings. Both models first received a supervised cold start on tool-use trajectories, and the teacher was then trained with GRPO~\citep{shao2024deepseekmath}. We use the teacher and the student cold-start checkpoint released by \citet{liao2026reopd}, so both methods start from identical models.

\paragraph{Data and evaluation.}
We use the agentic environment on mathematical reasoning with a Python interpreter. Cold-start traces follow ReTool~\citep{feng2025retool}, and 6.4K DAPO prompts~\citep{yu2025dapo} are used for teacher GRPO and student distillation. We evaluate on AIME24~\citep{aime24}, AIME25~\citep{aime25}, AMC23~\citep{li2024numinamath}, Minerva Math~\citep{lewkowycz2022minerva}, OlympiadBench~\citep{he2024olympiadbench}, and MATH500~\citep{hendrycks2021math500}. 

\paragraph{Teacher pool.}
We reuse ReOPD's released pool of teacher GRPO rollouts. ReOPD retained each turn-$t$ record with probability $\kappa^{t-1}$, where $\kappa=0.6$. The resulting pool contains $N=54{,}706$ records, half with empty first-turn histories. ReOPD samples the retained records uniformly without replacement. AdaOPD samples from $q_a$ with replacement, so its reweighting acts on top of the pool's existing depth bias. The rollouts span several GRPO checkpoints, so ratios computed against the final teacher measure policy compatibility with the retained histories (Section~\ref{sec:setup}). Both methods train using recorded observations and end each rollout after generating the current action.

\paragraph{Baselines.}
Our main baseline is ReOPD, trained with the same code, data, hardware, and seed as AdaOPD. It samples uniformly without replacement and gives all token positions unit weight. We also report three reference results from \citet{liao2026reopd}: \emph{Base}, the pretrained Qwen3-8B before task-specific training, \emph{Cold Start}, the student initialization, and \emph{OPD}, which generates complete student trajectories through the live environment. These scores come from the original runs and evaluation code.

\paragraph{Implementation details.}
Both runs use the same training configuration: 120 updates, each on a batch of 256 records with one student action per record; Adam with a constant learning rate of $10^{-6}$; unit-temperature sampling; and at most $J_{\max}=8{,}192$ generated tokens per action within a context of 16,384 tokens. The student generates one turn per record and executes no tool call. AdaOPD uses $\eta=0.005$ and $\gamma=0.5$, so $\alpha_h=\alpha_t=0.0025$, and $c_a=c_b=3$. We chose $(\eta,\gamma)$ on the validation prompts in a preliminary 60-update sweep with a Qwen3-8B teacher and a Qwen3-4B-Instruct student, and did not tune them for the pair reported here. The small exponents reflect the scale of the log ratios, which sum over hundreds to thousands of tokens. We compute the history weights once, from the initial student, and do not refresh them ($K\geq U$).

\paragraph{Checkpoints and statistics.}
We save a checkpoint every 20 updates and evaluate it on the validation prompts. Table~\ref{tab:main-math} reports both methods after 100 updates, the checkpoint at which ReOPD's validation accuracy peaks.

\begin{table}[!t]
  \caption{\textbf{Distillation on mathematical reasoning with Python.} Accuracy (\%) on six benchmarks; Avg.\ is the macro average. Base, Cold Start, and OPD are reported by \citet{liao2026reopd}. ReOPD and \ours{} are trained in our pipeline from the same released checkpoints and replay pool and evaluated after 100 updates. Bold marks the best result in each column.}
  \label{tab:main-math}
  \centering
  \footnotesize
  \setlength{\tabcolsep}{6pt}
  \begin{tabular}{@{}lccccccc@{}}
    \toprule
    \textbf{Method} & \textbf{AIME24} & \textbf{AIME25} & \textbf{AMC23} & \textbf{Minerva} & \textbf{Olympiad} & \textbf{MATH500} & \textbf{\textit{Avg.}} \\
    \midrule
    \multicolumn{8}{l}{\textit{Teacher: Qwen3-30B-A3B-Instruct}} \\
    \multicolumn{8}{l}{\textit{Student: Qwen3-8B}} \\
    \cmidrule(lr){1-8}
    Base & 21.3 & 11.3 & 43.1 & 37.2 & 34.4 & 64.8 & 35.3 \\
    Cold Start & 23.9 & 19.6 & 67.8 & 38.6 & 49.0 & 82.0 & 46.8 \\
    OPD & 40.8 & 29.2 & 77.8 & \textbf{45.1} & \textbf{56.9} & 89.0 & 56.5 \\
    ReOPD & 40.8 & 33.8 & \textbf{83.4} & 42.5 & 55.6 & 88.1 & 57.4 \\
    \rowcolor{oursbg}
    \ours & \textbf{44.2} & \textbf{36.3} & 82.2 & 44.0 & 56.2 & \textbf{89.2} & \textbf{58.7} \\
    \bottomrule
  \end{tabular}
\end{table}

\subsection{Main Results}
\label{sec:exp-main}

\paragraph{Accuracy.}
After 100 updates, AdaOPD achieves 58.7\% macro accuracy across six benchmarks, a difference of 1.3 percentage points over ReOPD (Table~\ref{tab:main-math}). AdaOPD scores higher on five benchmarks, with the largest gains on AIME24 and AIME25. ReOPD scores higher on AMC23. 
At 100 updates, the share of samples that reach the evaluation budget falls from 15.2\% with ReOPD to 10.2\% with AdaOPD, averaged across benchmarks. Truncation is lower for AdaOPD on all six benchmarks. AIME24 and AIME25 show both the largest reductions in truncation and the largest gains in accuracy.

\begin{figure}[!t]
  \centering
  \includegraphics[width=\textwidth]{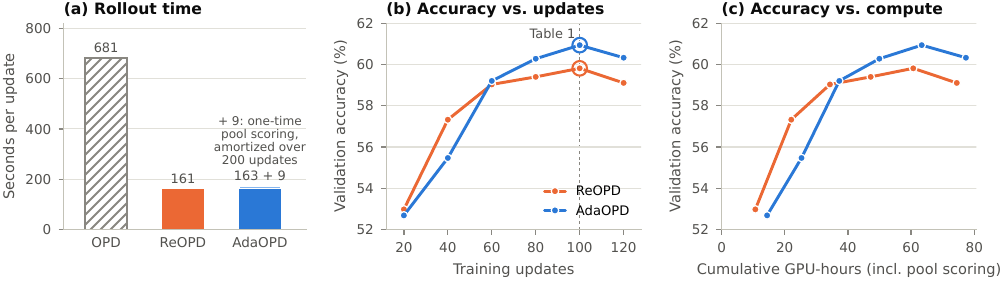}
  \caption{\textbf{Training cost and validation accuracy} (Qwen3-30B-A3B-Instruct teacher, Qwen3-8B student, one node with eight GPUs). (a) Mean rollout time per update: generating the current actions and scoring them with the teacher. The light segment is AdaOPD's one-time scoring of the pool by the teacher (1,226\,s) and by the initial student (638\,s), amortized over updates. The hatched OPD bar is our ReOPD time scaled by the ratio of OPD to ReOPD rollout time that \citet{liao2026reopd} report on math (169\,s vs.\ 40\,s per step, Qwen3-8B teacher, Qwen3-4B-Instruct student, eight H100 GPUs). (b) Validation accuracy over the first 120 updates on 1,024 held-out prompts (four samples each); rings mark the checkpoint reported in Table~\ref{tab:main-math}. Each update is one OPD iteration: a batch of 256 replayed records and one optimizer step. (c) Validation accuracy against cumulative GPU-hours: eight GPUs times the wall-clock time of the training updates, including AdaOPD's one-time scoring and excluding checkpointing and evaluation.}
  \label{fig:efficiency}
\end{figure}

\paragraph{Validation curves.}
Figure~\ref{fig:efficiency}b shows that AdaOPD starts behind ReOPD but nearly closes the gap by 60 updates. AdaOPD then leads at every subsequent checkpoint.

\paragraph{Replay and token-weight diagnostics.}
With $\alpha_h=0.0025$, the initial history sampler has a relative effective sample size of $1/(N\sum_i q_a(i)^2)=0.82$. Clipping sets 4.9\% of log weights to the lower bound $-c_a$. First-turn records account for 50\% of the pool and receive 70\% of the sampling probability. Within turns two to four, the Spearman correlation between $L_i^{\mathrm{out}}$ and history length in characters ranges from $-0.92$ to $-0.91$. Among second-turn records, the shortest quintile receives 1.7 times its uniform sampling probability, and the longest receives 0.15 times its uniform probability. Over all updates, AdaOPD samples about 30.8K distinct records, compared with 51.2K for ReOPD. Token weighting shifts supervision earlier within each action: the mean weight falls from 0.74 in the first tenth of an action to 0.12 in the last tenth, and the relative effective sample size is 0.45 per batch.

\paragraph{Training cost.}
Generating and scoring the 256 current actions takes an average of 163\,s per update for AdaOPD and 161\,s for ReOPD. Full updates, including optimization, take 293\,s and 299\,s, respectively (Figure~\ref{fig:efficiency}a). AdaOPD adds two one-time passes over the pool: 1,226\,s for teacher scoring and 638\,s for scoring with the initial student. The teacher scores can be reused across students. Including the scoring cost, AdaOPD reaches 60.3\% validation accuracy after 80 updates (49.9 GPU-hours), above ReOPD's peak of 59.8\% after 100 updates (60.7 GPU-hours; Figure~\ref{fig:efficiency}c).

\section{Conclusion}
\label{sec:conclusion}

When multi-turn distillation relies on a fixed replay pool, the student must learn from histories recorded under another policy while generating its own output for the current turn. This raises two decisions about teacher supervision: how often to replay each history, and how much weight to give the teacher's feedback at each token position. AdaOPD makes both decisions through one KL projection over prediction contexts. It uses the student-to-teacher likelihood ratio of recorded actions to sample histories and the teacher-to-student likelihood ratio of tokens already generated in the current turn to weight the reverse-KL loss. Both adjustments use policy scores and require no live environment interaction during student training.

\section*{Impact Statement}

AdaOPD reduces the amount of environment interaction required to distill tool-using language models. Lower distillation costs can make smaller agents easier to train and deploy. These agents may inherit teacher errors and unsafe tool-use behavior, so wider deployment can increase exposure to those failures. Our experiments use public benchmarks and publicly released model checkpoints.

\clearpage
\newpage
\bibliographystyle{arxiv-template/plainnat}
\bibliography{references}

\end{document}